\documentclass[11pt,a4paper]{article}

\usepackage[T1]{fontenc}
\usepackage{lmodern}
\usepackage[margin=2.5cm]{geometry}
\usepackage{amsmath,amssymb,amsthm}
\usepackage{booktabs}
\usepackage{graphicx}
\usepackage{enumitem}
\usepackage{xcolor}
\usepackage{float}
\usepackage{algorithm}
\usepackage{algpseudocode}
\usepackage{tikz}
\usepackage{dsfont}
\usetikzlibrary{positioning,arrows.meta,fit,calc,backgrounds}
\usepackage[colorlinks=true,linkcolor=blue!50!black,citecolor=blue!50!black,urlcolor=blue!50!black]{hyperref}

\newtheorem{remark}{Remark}

\newcommand{\oplusm}{\oplus}
\newcommand{\otimesm}{\otimes}
\newcommand{\eps}{\varepsilon}
\newcommand{\Cset}{\mathcal{C}}
\newcommand{\pos}[1]{\left(#1\right)^{+}}
\newcommand{\ind}{\mathds{1}} % indicator function (package dsfont)

\title{Deeper in the Tropics:\\[1mm]
\large Transferable Neural Scheduling on Switched Max-Plus Models}
\author{Boussad ADDAD}
\date{December 2026}

\begin{document}
\maketitle

\begin{abstract}
Discrete event systems governed by synchronization and delays are linear in the max-plus algebra, and switched max-plus linear once resource conflicts are resolved. An initial work \cite{addad2026} used this exact recursion as the environment of reinforcement learning (RL) for repetitive job shops with due-date tracking. Its linear dispatching policy beat classical rules, but lost to a non-myopic one-round model-predictive controller (MPC-1+) by 13--37\% on the larger shops; it caught up only when a hundred schedules per round were sampled from it and compared with the max-plus model at decision time. Here we ask whether a richer learned policy removes the need for that search. We replace the linear score by a small neural network inside the same Giffler--Thompson conflict-resolution scheme, give it 19 features instead of 7 (conflict-set context, a one-step look-ahead computed on the partial max-plus schedule, and downstream congestion), make the release dates a state-dependent function learned by a second network, and train both heads jointly with a proximal policy optimization (PPO) update written for this factorized hybrid action, with Polyak parameter averaging. Every feature is normalized by the period and every score is computed per operation, so one network runs unchanged on shops of any size. On six settings ($3\times3$ to $10\times5$ shops, exact and noisy durations, 5 training seeds, 40 test instances each), the greedy policy, with no search at test time, has a lower mean cost than MPC-1+ in all six, by 6.0--52.3\% (the bootstrap interval excludes zero in three), while deciding 37--91 times faster; its mean cost is also below that of the earlier search-augmented controller in four settings. The state-dependent release dates, which now bind in about 70\% of the job-rounds, are 8--15\% better than the best constant offset on the $6\times4$ (exact) and $10\times5$ shops.

A key finding concerns transferability: since the policy is defined per operation and per job, one neural network runs on shops of any size, and policies generalize to shops larger than those they were trained on. For instance, a policy trained on $20\times10$ shops, applied zero-shot to $50\times20$ shops (1\,000 operations per round), achieves a per-instance cost ratio (geometric mean over the test instances) of 0.31 relative to the best rule tuned for that size, and outperforms it on all 40 test instances.
The code is released (MIT license)
\end{abstract}


%==============================================================================
\section{Introduction}
%==============================================================================

Reinforcement learning (RL) is limited by the cost and fidelity of the simulator it learns from. For discrete event systems (DES) driven by synchronization and delays, such as manufacturing lines, job shops or cyclic transport networks, there is an exact simulator that is cheaper than event-queue or fixed-step engines: when no resource is shared the event dates obey a linear recursion in the max-plus semiring (timed event graphs, \cite{baccelli1992,heidergott2006}), and when resources are shared the recursion becomes \emph{switched} max-plus linear once every conflict is resolved (networked conflicting timed event graphs, NCTEGs \cite{addad2012}; switching max-plus linear systems \cite{vandenboom2006}).

In a previous paper \cite{addad2026} (hereafter [v1]) we proposed to use this recursion as the environment of RL. We formalized the Markov decision process, proved that it is translation equivariant (so dates can be observed relative to a reference date) and that encoding a mode by a sequence of operations always gives live, deadlock-free modes, and benchmarked compiled sparse max-plus simulators against event-driven and time-driven engines (up to $194\times$ and $419\times$ faster with identical outputs). As an application, a linear softmax dispatching policy with a Gaussian release offset was trained by REINFORCE on repetitive job shops with due-date tracking. It beat five dispatching rules, a myopic one-round MPC and a derivative-free search in the same policy class, but it lost by 13--37\% to MPC-1+, a one-round MPC whose candidate pool contains active schedules and whose objective has a terminal term. The learned policy caught up only when it was used to propose a hundred candidate schedules per round, which were then compared with the max-plus model at decision time.

That result left an open question: \emph{is the decision-time search compensating for a weak policy class?} The linear policy saw seven features of each operation, scored them linearly, and released jobs with a constant offset that, as the ablation of [v1] showed, almost never constrained anything. This paper answers the question with a deep version of the same approach.

\paragraph{Related work.} Deep RL for job-shop scheduling usually learns a dispatching rule end to end on a disjunctive-graph or Petri-net model of a single schedule, with graph neural networks that apply to instances of several sizes \cite{zhang2020,song2022,petrirl2024}; size generalization of neural combinatorial-optimization policies and multiple-rollout baselines are also studied in routing \cite{kool2019,kwon2020}. Max-plus models, on the other hand, have been controlled by model predictive control \cite{deschutter2001,vandenboom2006,vandenboom2020}, which optimizes over a horizon at every step. The setting here, a repetitive shop tracking due dates round after round with both release dates and conflict resolutions as decisions, sits between the two: the policy is learned, as in deep RL for scheduling, but on the exact switched max-plus model, whose structure provides the features, the liveness of the modes and the size independence of the policy. The related work of [v1] covers max-plus control and learning for scheduling in more detail.

\paragraph{Contributions.}
\begin{enumerate}[leftmargin=*]
\item \emph{Max-plus features for a neural dispatcher.} We extend the description of an operation from 7 to 19 features. The new ones are computed on the partial max-plus schedule at the moment of the decision: the context of the conflict set, a one-step look-ahead (how much the other candidates would be delayed, and how much later they and this operation would finish), downstream congestion and lateness history (Section~\ref{sec:features}).
\item \emph{A neural routing policy and a state-dependent release policy.} A small multilayer perceptron (MLP) scores each operation of a conflict set inside the Giffler--Thompson scheme of [v1], which keeps every mode live and every schedule active; a second MLP maps an 11-dimensional per-job state to the release offset of the job in the round (Sections~\ref{sec:policy}--\ref{sec:release}).
\item \emph{PPO for a factorized hybrid action.} The round action of the max-plus MDP is a release date per job (continuous) and a sequence of categorical conflict resolutions. We write the clipped surrogate of proximal policy optimization \cite{schulman2017} with one probability ratio per resolved conflict set and per release decision, evaluate it in one batched pass over all conflict sets of a batch, and deploy a Polyak average of the parameters (Section~\ref{sec:learning}).
\item \emph{Experiments without decision-time search.} On the six settings of [v1], the greedy policy has a lower mean cost than MPC-1+ in all six settings and decides 37--91 times faster; we report paired statistics, ablations of the release head and of the design choices, and the computational cost (Section~\ref{sec:results}).
\item \emph{Zero-shot transfer across shop sizes.} Because the policy is defined per operation and per job, one network applies to any number of jobs and machines. We train on four specifications and test on seven sizes from $3\times3$ to $50\times20$ (Section~\ref{sec:transfer}).
\end{enumerate}

\paragraph{Summary of the evidence and its limits.} The gains over MPC-1+ are large and consistent on the $10\times5$ shops ($-52\%$ and $-49\%$ in mean cost, better on 75\% and 95\% of the instances); on the smaller shops the mean cost is also lower, but the median per-instance ratio is close to one in two settings, so the advantage comes partly from instances on which MPC-1+ does badly. All results concern one family of random instances and one-round MPC baselines, and the design choices were selected in development runs on two of the six settings (Section~\ref{sec:protocol}). We state these limits where they matter.

%==============================================================================
\section{Background: Max-Plus Reinforcement Learning in a Nutshell}\label{sec:background}
%==============================================================================

This section recalls the model and the formulation of [v1]; proofs and the simulation benchmark are given there.

\subsection{Max-plus algebra and switched max-plus linear systems}
The max-plus semiring has addition $a\oplusm b=\max(a,b)$ and multiplication $a\otimesm b=a+b$, with zero $\eps=-\infty$ and unit $0$; for matrices $(A\otimesm x)_i=\max_j(A_{ij}+x_j)$. In an NCTEG, a set of timed event graphs is connected by conflict places, i.e.\ shared resources. Once the conflict resolutions $d_n$ of round $n$ are fixed, the net restricted to the chosen arcs is a timed event graph, and its event dates obey
\begin{equation}
x(n+1)=A_0(d_n)\otimesm x(n+1)\;\oplusm\;A_1\otimesm x(n)\;\oplusm\;B\otimesm u(n+1),\qquad y(n+1)=C\otimesm x(n+1),
\label{eq:smpl}
\end{equation}
where $A_0$ holds the arcs inside a round (token-free places), $A_1$ the arcs from the previous round, $B$ the inputs and $C$ the outputs. When $A_0(d)$ has no circuit the smallest solution is $x(n+1)=A_0(d_n)^{*}\otimesm\big(A_1\otimesm x(n)\oplusm B\otimesm u(n+1)\big)$, and it is computed by one pass over the arcs in topological order, with one addition and one maximum per arc.

\subsection{The repetitive job shop}\label{sec:jobshop}
A job shop has $J$ jobs and $M$ machines; job $j$ visits every machine once along its route $\mu(j,1),\dots,\mu(j,M)$ with nominal durations $p_{jk}$, and every job is processed once per round $n=0,\dots,N-1$. Each machine is a conflict place whose resolution is the order of the operations of the round on it. With $e_{jk}(n)$ the completion date of operation $(j,k)$ in round $n$,
\begin{equation}
e_{jk}(n)=p_{jk}+\max\Big(e_{j,k-1}(n),\ e_{\pi(jk)}(n)\ \text{or}\ \max_{o\in\mathcal O_{\mu(j,k)}}e_o(n-1),\ \big[e_{jM}(n-1)\vee u_j(n)\big]_{k=1}\Big),
\label{eq:jobshop}
\end{equation}
where $\pi(jk)$ is the predecessor of the operation on its machine in the chosen order, or, for the first operation of the round on that machine, the machine becomes free when its last operation of the previous round completes ($\mathcal O_m$ is the set of operations on machine $m$); the last term says that a job restarts after its previous batch and after its release date $u_j(n)$. This is \eqref{eq:smpl} with $y_j(n)=e_{jM}(n)$. Durations can be random; the realized durations are revealed after each round, and all controllers decide with the nominal ones.

\subsection{The MDP and its two structural properties}
The round index is the time of the MDP. The state is the vector of dates at the end of round $n-1$, observed relative to a reference date $r_n$, together with the due dates; the action is the vector of release dates $u(n)$ and the conflict resolutions $d_n$; the transition is \eqref{eq:smpl}; the cost is
\begin{equation}
c_n=\sum_{j=1}^{J}w\big(\delta_j(n)\big)\,\delta_j(n)^2,\qquad \delta_j(n)=y_j(n)-Z_j(n),\qquad w=3\ \text{if}\ \delta>0,\ 1\ \text{otherwise},
\label{eq:cost}
\end{equation}
a just-in-time tracking cost summed over $N=8$ rounds. Two properties proved in [v1] shape the policy. \emph{Translation equivariance:} shifting all dates and due dates by a constant shifts the outputs by the same constant and leaves the cost unchanged, so dates can be observed relative to $r_n$ without loss of optimality. \emph{Liveness by sequence encoding:} if the machine orders are the restrictions to each machine of a single sequence of all operations in which every job's operations appear in route order, then $A_0(d)$ has no circuit and the mode is live.

\subsection{Sequential conflict resolution}\label{sec:gt}
The number of machine orders is $(J!)^M$ and many are deadlocked. As in [v1], $d_n$ is built by a sequence of decisions following Giffler and Thompson \cite{giffler1960}. Let $a_j$ be the date at which job $j$ is ready for its next unscheduled operation (initially $\max(u_j(n),y_j(n-1))$) and $b_m$ the date at which machine $m$ becomes free. For every job with an unscheduled operation $o=(j,k)$, the earliest start is $\mathrm{est}_o=\max(a_j,b_{\mu(j,k)})$, a max-plus product, and the earliest completion is $\mathrm{ect}_o=\mathrm{est}_o+p_{jk}$. The operation with the smallest $\mathrm{ect}$ identifies the machine $m^\star$ to be resolved; the \emph{conflict set} $\Cset_t$ contains the unscheduled operations on $m^\star$ whose earliest start is before that completion date. The policy picks one operation of $\Cset_t$, which is appended to the order of $m^\star$, and $a_j$, $b_{m^\star}$ are updated. After $JM$ steps the round's mode is complete; it is live by the property above, and the schedule is active for the nominal durations. Singleton conflict sets require no decision.

\subsection{What the linear policy of [v1] achieved}\label{sec:v1}
In [v1] the score of an operation was linear in seven features (earliest start, projected slack, duration, remaining work, due date, negative part of the slack, fraction of remaining operations), and the release offset was a single learned constant per policy. Trained by REINFORCE \cite{williams1992}, this policy lowered the mean cost by 24--62\% relative to the best dispatching rule or myopic MPC, but MPC-1+ was 13--37\% better on the $6\times4$ and $10\times5$ shops. The ablation showed that the learned offsets ($0.94\,T$--$1.30\,T$) mostly released jobs as early as possible, so that the release head contributed little; and the decision-time search (RL + search with $K=100$ sampled schedules) beat MPC-1+ in five of six settings at a third of its decision time. The method of the next section addresses each of these three observations.

%==============================================================================
\section{Deep Max-Plus Reinforcement Learning}\label{sec:method}
%==============================================================================

\subsection{Overview}
\begin{figure}[ht]
\centering
\resizebox{\textwidth}{!}{%
\begin{tikzpicture}[
  font=\small, >={Stealth[length=2.2mm]},
  box/.style={draw, rounded corners=2pt, align=center, inner sep=5pt},
  head/.style={box, fill=blue!6, draw=blue!50!black},
  sim/.style={box, fill=orange!8, draw=orange!70!black},
  lrn/.style={box, fill=green!7, draw=green!45!black, dashed},
  lab/.style={font=\footnotesize\itshape, text=black!75, align=center}]
\node[box, text width=3.4cm, minimum height=3.9cm] (state) at (0,0.3) {\textbf{State of round $n$}\\[3pt] dates relative to $r_n$:\\ previous completions $y(n{-}1)$,\\ machine free dates $b$,\\ due dates $Z(n)$, $Z(n{+}1)$};
\node[head, text width=7.0cm] (rel) at (7.6,2.5) {\textbf{Release head} (one call per job)\\[3pt] $r_j(n)\in\mathbb R^{11}\ \longrightarrow\ \mathrm{MLP}_\psi\ \longrightarrow\ \mu_j,\qquad \tau_j=0.5\,T\,\mathrm{softplus}(\mu_j+\sigma\xi)$\\[2pt] $u_j(n)=\max\big(u_j(n{-}1),\,Z_j(n)-P_j-\tau_j\big)$};
\node[head, text width=4.4cm] (gt) at (5.3,-1.8) {\textbf{Giffler--Thompson step $t$}\\[3pt] earliest completion $\Rightarrow$\\ machine $m^\star$, conflict set $\Cset_t$};
\node[head, text width=4.9cm] (score) at (11.2,-1.8) {\textbf{Routing head}\\[3pt] $\varphi(o)\in\mathbb R^{19}$ read off the partial\\ max-plus schedule\\[2pt] $s_\theta(o)=\mathrm{MLP}_\theta(\varphi(o))$\\[2pt] $\pi(o)=\mathrm{softmax}_{o\in\Cset_t}\,s_\theta(o)$};
\node[sim, text width=4.9cm, minimum height=3.9cm] (mp) at (19.0,0.3) {\textbf{Max-plus round}\\[3pt] $x(n{+}1)=A_0(d_n)^{*}\otimes\big(A_1\otimes x(n)\oplus B\otimes u(n{+}1)\big)$\\[2pt] with the realized durations\\[4pt] cost $c_n=\sum_j w(\delta_j)\,\delta_j^2$};
\draw[->] ([yshift=0.9cm]state.east) -- ++(0.7,0) |- (rel.west);
\draw[->] ([yshift=-0.9cm]state.east) -- ++(0.7,0) |- (gt.west);
\draw[->] (gt.north |- rel.south) -- node[lab, right] {$u(n)$ sets the job ready dates} (gt.north);
\draw[->] (gt.east) -- (score.west);
\draw[->] (score.south) -- ++(0,-0.6) -| (gt.south);
\node[lab, anchor=north] at (8.25,-3.75) {chosen operation appended to the order of $m^\star$; repeated until all $JM$ operations are scheduled};
\draw[->] (score.east) -- node[lab, above] {mode $d_n$ (live)} (mp.west |- score.east);
\draw[->] (rel.east) -- node[lab, above] {release dates $u(n)$} (mp.west |- rel.east);
\draw[->] (mp.north) -- (19.0,4.6) -- node[lab, above] {state of round $n{+}1$ \ (dates re-referenced to $r_{n+1}$: translation equivariance)} (0,4.6) -- (state.north);
\node[lrn, text width=13.5cm] (ppo) at (9.5,-5.6) {\textbf{Training}: PPO with one probability ratio per resolved conflict set and per release decision, entropy bonus, KL early stop; Polyak averaging of $(\theta,\psi)$; checkpoint chosen on tuning instances};
\draw[->, dashed, green!45!black] (mp.south) |- node[lab, pos=0.25, right] {costs $\to$ advantages} (ppo.east);
\end{tikzpicture}}
\caption{One round of the deep max-plus controller. The release head sets the release dates from a per-job state; the routing head resolves the machine conflicts one at a time, scoring each candidate operation from features of the partial max-plus schedule; the max-plus recursion with the realized durations gives the dates and the cost of the round. Blue: learned components; orange: the exact max-plus model.}
\label{fig:arch}
\end{figure}
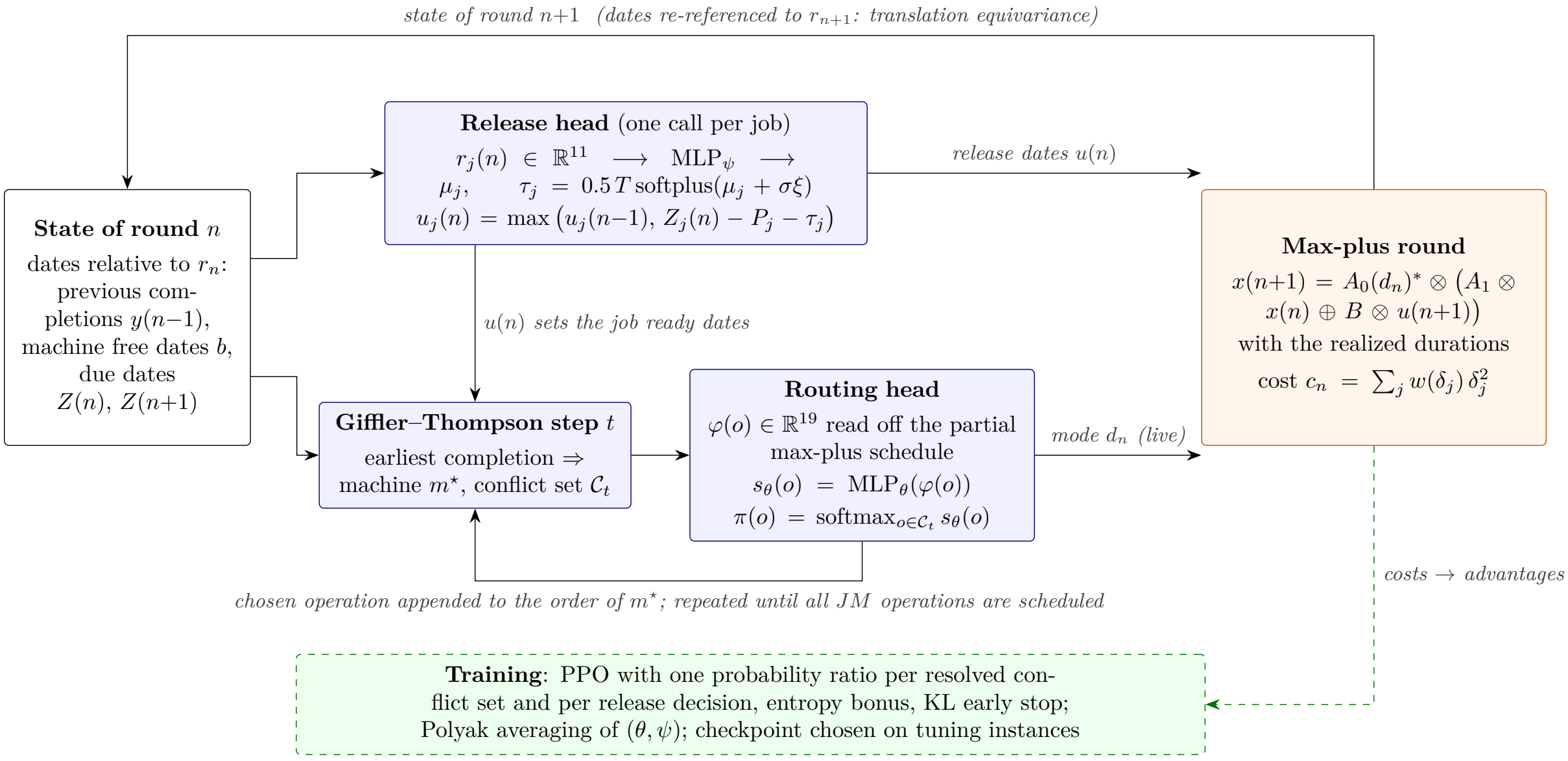

Figure~\ref{fig:arch} shows one round of the controller. A release head maps the state of each job to a release offset; then the Giffler--Thompson loop resolves the conflicts one by one, each time scoring the operations of the conflict set with a neural network applied to features read off the partial max-plus schedule; finally the max-plus recursion, with the realized durations, produces the dates of the round and its cost. Both networks are trained jointly by PPO on the rollouts.

\subsection{Operation features computed on the partial max-plus schedule}\label{sec:features}
At step $t$ of the Giffler--Thompson loop the partial schedule is summarized by the job ready dates $a_j$, the machine free dates $b_m$, and the unscheduled nominal work $W_m$ left in the round on each machine. For an operation $o=(j,k)\in\Cset_t$ we write $\mathrm{est}_o$, $p_o=p_{jk}$, $\mathrm{ect}_o$ as in Section~\ref{sec:gt}, $R_o$ for the nominal work of job $j$ after the operation, and
\[
\sigma_o=Z_j(n)-(\mathrm{est}_o+p_o+R_o)
\]
for its projected slack. All dates are measured from a reference date $r_n$, the earliest date at which a batch of the round can start, $r_n=\min_j\max\big(u_j(n),\,y_j(n-1)\big)$; all durations and dates are divided by the period~$T$. Table~\ref{tab:features} lists the 19 features. Features 1--7 are those of [v1]. Features 8 and 9 look one step ahead in the route and one round ahead in time. Features 10--14 describe the operation \emph{relative to the other candidates}: if $o$ is given the machine first, every other candidate $o'$ is postponed to $\mathrm{ect}_o$, so that its delay and the increase of its projected lateness are
\[
\mathrm{ect}_o-\mathrm{est}_{o'}\qquad\text{and}\qquad \pos{\mathrm{ect}_o-\mathrm{est}_{o'}-\sigma_{o'}}-\pos{-\sigma_{o'}};
\]
conversely, if $o$ waits for the candidate that completes first, it is delayed by $\Delta_o=\pos{\min_{o'\neq o}\mathrm{ect}_{o'}-\mathrm{est}_o}$. These quantities are max-plus computations on the partial schedule, a one-step look-ahead of exactly the kind a model-based controller would perform, but read by the policy instead of searched over. Features 15--16 describe history and downstream congestion, and features 17--19 are shared by all operations of a conflict set: they cancel in a linear softmax, but a nonlinear score can use them to weigh the other features differently in a crowded machine or near the end of the horizon.

\begin{table}[ht]
\centering
\caption{Features of an operation $o=(j,k)$ of the conflict set $\Cset_t$ on machine $m^\star$. Dates are relative to $r_n$; every quantity except 7, 18 and 19 is divided by $T$. $W_m$: unscheduled nominal work of the round on machine $m$; $\mu(j,k+1)$: next machine of the job (features 8 and 16 are 0 for the last operation); $Z_j(N):=Z_j(N-1)+T$.}
\label{tab:features}
\scriptsize
\setlength{\tabcolsep}{4pt}
\begin{tabular}{r l l}
\toprule
& Feature & Definition\\
\midrule
1 & earliest start & $\mathrm{est}_o$\\
2 & projected slack & $\sigma_o$\\
3 & duration & $p_o$\\
4 & remaining work after $o$ & $R_o$\\
5 & due date & $Z_j(n)$\\
6 & negative part of the slack & $\min(\sigma_o,0)$\\
7 & fraction of remaining operations & $(M-k)/M$\\
\midrule
8 & downstream machine & $b_{\mu(j,k+1)}-\mathrm{ect}_o$ \quad (waiting at the next machine anyway)\\
9 & next-round slack & $Z_j(n+1)-(\mathrm{ect}_o+R_o+P_j)$\\
\midrule
10 & relative urgency & $\sigma_o-\min_{o'\in\Cset_t}\sigma_{o'}$\\
11 & idle time inserted on $m^\star$ & $\mathrm{est}_o-\min_{o'\in\Cset_t}\mathrm{est}_{o'}$\\
12 & mean delay imposed on the others & $\frac{1}{|\Cset_t|-1}\sum_{o'\neq o}(\mathrm{ect}_o-\mathrm{est}_{o'})$\\
13 & lateness imposed on the others & $\sum_{o'\neq o}\big[\pos{\mathrm{ect}_o-\mathrm{est}_{o'}-\sigma_{o'}}-\pos{-\sigma_{o'}}\big]$\\
14 & own lateness if it waits & $\pos{\Delta_o-\sigma_o}-\pos{-\sigma_o}$, \ $\Delta_o=\pos{\min_{o'\neq o}\mathrm{ect}_{o'}-\mathrm{est}_o}$\\
\midrule
15 & lateness of the previous batch & $y_j(n-1)-Z_j(n-1)$ \quad (0 in the first round)\\
16 & downstream congestion & $W_{\mu(j,k+1)}$\\
17 & congestion of $m^\star$ (shared) & $W_{m^\star}$\\
18 & conflict-set size (shared) & $|\Cset_t|/J$\\
19 & horizon (shared) & $n/N$\\
\bottomrule
\end{tabular}
\end{table}

\subsection{Neural routing policy}\label{sec:policy}
The score of an operation is a two-hidden-layer perceptron with $\tanh$ activations,
\begin{equation}
s_\theta(o)=w_3^{\top}\tanh\!\Big(W_2^{\top}\tanh\big(W_1^{\top}\varphi(o)+b_1\big)+b_2\Big)+b_3,\qquad W_1\in\mathbb R^{19\times32},\ W_2\in\mathbb R^{32\times32},
\label{eq:mlp}
\end{equation}
(1\,729 parameters), and the probability of choosing $o$ in the conflict set is
\begin{equation}
\pi_\theta(o\mid\Cset_t)=\frac{\exp\big(s_\theta(o)/\tau_s\big)}{\sum_{o'\in\Cset_t}\exp\big(s_\theta(o')/\tau_s\big)},
\label{eq:softmax}
\end{equation}
with temperature $\tau_s=1$ during training. The probability of the round's mode is the product of these factors over the non-singleton conflict sets. At test time the policy takes the argmax in every conflict set. The output layer is initialized with small weights, so the initial policy is close to a uniformly random choice; the dispatching rules of [v1] are the special case of a linear score on features 1--7.

\begin{remark}[Size independence]\label{rem:size}
The score \eqref{eq:mlp} is computed for each operation from features that are dimensionless (dates over $T$, counts over $J$, $M$ or $N$), and the softmax \eqref{eq:softmax} is permutation equivariant over the conflict set. The policy therefore has the same parameters for every number of jobs and machines, and a network trained on one shop size can be run on any other. Whether it performs well there is an empirical question, addressed in Section~\ref{sec:transfer}.
\end{remark}

\subsection{State-dependent release dates}\label{sec:release}
At the start of round $n$, the release head reads for every job $j$ a vector $r_j(n)\in\mathbb R^{11}$ of dates relative to $s_j=Z_j(n)-P_j$, the latest start of the batch that would meet its due date without any waiting, divided by $T$: (1) the completion of the previous batch $y_j(n-1)$; (2) the free date of the job's first machine; (3) the mean and (4) the latest machine free date; (5) the route bottleneck $\max_k\big(b_{\mu(j,k)}-s_j-\sum_{k'<k}p_{jk'}\big)$; (6) the due date relative to the mean due date of the round; (7) the job's own work $P_j$; (8) the work of all jobs due no later than $j$, per machine, $\sum_{i:Z_i\le Z_j}P_i/M$; (9) the load of the first machine; (10) the lateness of the previous batch; (11) $n/N$. A one-hidden-layer perceptron with 16 $\tanh$ units (209 parameters) gives a mean $\mu_\psi(r_j(n))$, and
\begin{equation}
\begin{aligned}
\tau_j(n)&=0.5\,T\,\mathrm{softplus}\big(\mu_\psi(r_j(n))+\sigma\xi_{j,n}\big),\qquad \xi_{j,n}\sim\mathcal N(0,1),\\
u_j(n)&=\max\big(u_j(n-1),\,Z_j(n)-P_j-\tau_j(n)\big).
\end{aligned}
\label{eq:release}
\end{equation}
The offset $\tau_j(n)$ is the lead time granted to job $j$ in round $n$; the maximum keeps release dates non-decreasing. Exploration is Gaussian on the pre-activation, with $\sigma$ decaying from $0.5$ to $0.1$; at test time $\xi=0$. With the output bias at zero, the initial offset is $0.35\,T$ for every job, as in [v1].

\subsection{Learning: PPO for a factorized hybrid action}\label{sec:learning}

\paragraph{Rollouts and advantages.} Each iteration draws $n_{\mathrm{inst}}$ fresh random instances and runs $R$ rollouts of the exploring policy on each, with the same realization of the durations for the rollouts of an instance. For rollout $r$ of instance $i$ the return-to-go of round $n$ is $G^{ir}_n=-\sum_{n'\ge n}c^{ir}_{n'}$ and its advantage is $A^{ir}_n=G^{ir}_n-\frac1R\sum_{r'}G^{ir'}_n$: the baseline is the mean over rollouts that share the instance, the round and the noise, so that a difference of return is due to the decisions only (a shared-baseline construction also used in \cite{kwon2020}). Advantages are divided by their standard deviation over the batch. Every decision taken in round $n$ of rollout $(i,r)$, i.e.\ every resolved conflict set and every release offset, inherits $A^{ir}_n$.

\paragraph{Clipped surrogate.} Let $\mathcal D$ be the set of resolved conflict sets in the batch, $a_d$ the operation chosen in $d$, and $\rho_d=\pi_\theta(a_d\mid\Cset_d)/\pi_{\theta_{\mathrm{old}}}(a_d\mid\Cset_d)$; let $\mathcal R$ be the set of release decisions and $\rho_q=\mathcal N(\mu_\psi(r_q)+\sigma\xi_q;\mu_\psi(r_q),\sigma^2)/\mathcal N(\mu_{\psi_{\mathrm{old}}}(r_q)+\sigma\xi_q;\mu_{\psi_{\mathrm{old}}}(r_q),\sigma^2)$ the ratio for the pre-activation actually sampled. The objective maximized on each minibatch is
\begin{equation}
L(\theta,\psi)=\frac1{|\mathcal D|}\sum_{d\in\mathcal D}\Big[\min\big(\rho_dA_d,\ \mathrm{clip}(\rho_d,1\pm\epsilon)A_d\big)+c_H\,H_d\Big]
+\frac1{|\mathcal R|}\sum_{q\in\mathcal R}\min\big(\rho_qA_q,\ \mathrm{clip}(\rho_q,1\pm\epsilon)A_q\big),
\label{eq:ppo}
\end{equation}
where $H_d$ is the entropy of the softmax on $\Cset_d$. 
Because the scores of a conflict set enter only through its softmax, the gradient with respect to the score of an operation $i\in\Cset_d$ is
\begin{equation}
\begin{aligned}
\frac{\partial L_d}{\partial s_i}&=g_d\big(\ind[i=a_d]-\pi_i\big)-c_H\,\pi_i\big(\log\pi_i+H_d\big),\\
g_d&=\rho_dA_d\;\ind\big[(A_d\ge0\ \wedge\ \rho_d<1+\epsilon)\ \vee\ (A_d<0\ \wedge\ \rho_d>1-\epsilon)\big],
\end{aligned}
\label{eq:grad}
\end{equation}
where $\ind[i=a_d]-\pi_i=\partial\log\pi_\theta(a_d\mid\Cset_d)/\partial s_i$, and the indicator in $g_d$ equals 1 exactly when the unclipped term $\rho_dA_d$ attains the minimum in \eqref{eq:ppo}; when the clipped term is the smaller one, it is the constant $(1\pm\epsilon)A_d$ and contributes no gradient. This condition is not the same as $\rho_d\in[1-\epsilon,1+\epsilon]$: for $A_d>0$ and $\rho_d<1-\epsilon$, for instance, the unclipped term is still the minimum and the conflict set keeps its gradient. The gradient with respect to $\theta$ is $\sum_d\sum_{i\in\Cset_d}\frac{\partial L_d}{\partial s_i}\nabla_\theta s_\theta(i)$. We store during the rollout the feature vectors of all operations of every resolved conflict set together with the index of its set and the chosen flag; the softmax of every set is then recomputed under new parameters in one batched pass (segment-wise maximum and sum), and the coefficients \eqref{eq:grad} are backpropagated through the MLP in a single matrix product per layer. The release head is handled in the same way, with the same indicator applied to its ratio $\rho_q$ and with $\partial\log\mathcal N/\partial\mu=(\text{pre-activation}-\mu)/\sigma^2$ in place of $\ind[i=a_d]-\pi_i$.

\paragraph{Optimization and model selection.} Each batch is used for 4 epochs of 4 minibatches (random subsets of conflict sets and of release decisions), with Adam \cite{kingma2015}, $\epsilon=0.2$, $c_H=0.01$; the epochs stop early when the approximate Kullback--Leibler divergence of the routing policy exceeds $1.5\times0.02$. The step sizes ($0.01$ for the routing head, $0.03$ for the release head) decay linearly to 10\% of their initial value. We keep a Polyak average of the parameters \cite{polyak1992} with factor $0.9$; every 10 iterations the averaged greedy policy is evaluated on 12 tuning instances and the checkpoint with the lowest tuning cost is deployed. The baselines use the same 12 tuning instances to choose their parameters, and the test instances are never used for selection. Algorithm~\ref{alg:train} summarizes the procedure.

\begin{algorithm}[ht]
\caption{Deep max-plus RL (one training seed)}\label{alg:train}
\small
\begin{algorithmic}[1]
\State initialize $\theta,\psi$ (small output layers); $\bar\theta\gets\theta$, $\bar\psi\gets\psi$; $\sigma\gets0.5$
\For{iteration $=1,\dots,I$}
  \For{$i=1,\dots,n_{\mathrm{inst}}$} \Comment{fresh instance, one noise realization}
    \For{$r=1,\dots,R$}
      \For{round $n=0,\dots,N-1$}
        \State release offsets $\tau_j(n)$ by \eqref{eq:release}; record $(r_j(n),\text{pre-activation})$
        \State Giffler--Thompson loop: sample $o\sim\pi_\theta(\cdot\mid\Cset_t)$; record features of $\Cset_t$, set index, chosen flag
        \State max-plus round \eqref{eq:smpl} with realized durations $\Rightarrow$ dates, cost $c^{ir}_n$
      \EndFor
    \EndFor
    \State $A^{ir}_n\gets G^{ir}_n-\mathrm{mean}_{r'}G^{ir'}_n$
  \EndFor
  \State normalize advantages; compute $\log\pi_{\theta_{\mathrm{old}}}$ and $\mu_{\psi_{\mathrm{old}}}$ for all recorded decisions
  \State 4 epochs $\times$ 4 minibatches: Adam ascent on \eqref{eq:ppo} using \eqref{eq:grad}; stop if KL $>1.5\times0.02$
  \State $\bar\theta\gets0.9\,\bar\theta+0.1\,\theta$, \ $\bar\psi\gets0.9\,\bar\psi+0.1\,\psi$; \ $\sigma\gets\max(0.1,0.99\,\sigma)$; decay step sizes
  \State every 10 iterations: evaluate greedy $(\bar\theta,\bar\psi)$ on the tuning instances; keep the best
\EndFor
\State \Return best averaged checkpoint
\end{algorithmic}
\end{algorithm}

\subsection{Implementation and verification}\label{sec:impl}
The Giffler--Thompson decoding with the MLP score and the feature computation, the round simulator and the event-driven and time-driven references are compiled with Numba \cite{lam2015}; a vectorized NumPy implementation is kept as reference. At start-up the code checks on random cases that (i) the max-plus matrix model \eqref{eq:smpl} with an explicit Kleene star and the fast evaluator agree; (ii) the NumPy and Numba decoders give the same schedules, the same feature rows and set indices, the same score-function coefficients and leave the random generator in the same state, for linear scores, random MLPs and all three feature sets; (iii) the batched backpropagation through the MLP agrees with finite differences; (iv) the event-driven simulator reproduces the max-plus dates exactly. With the new features and the zero weights of the dispatching rules on them, all baselines give exactly the costs reported in [v1], which also confirms that the instances are the same.

%==============================================================================
\section{Experimental Setup}\label{sec:setup}
%==============================================================================

\paragraph{Instances and settings.} As in [v1]: routes are random permutations of the machines, durations are uniform integers in $\{1,\dots,9\}$, the period is $T=1.1\max_m(\text{load of }m)$, and the due dates are $Z_j(n)=nT+P_j+U_j(n)$ with $U_j(n)\sim\mathcal U(0,T)$, over $N=8$ rounds. The six settings are $3\times3$, $6\times4$ and $10\times5$ shops with exact durations and with realized durations equal to the nominal ones times $\mathcal U(0.7,1.3)$.

\paragraph{Baselines.} Random choice in the conflict sets; five dispatching rules (EST/FIFO, EDD, least slack, SPT, MWKR) and the variant of MWKR that counts only the work after the operation; MPC-1, a myopic one-round MPC (exhaustive over the 1\,680 job sequences of $3\times3$ shops, best of 3\,000 random sequences otherwise); MPC-1+, the non-myopic one-round MPC of [v1], whose pool contains the six rule schedules and 300 random-priority Giffler--Thompson schedules and whose objective adds the terminal term $\lambda T\sum_m(b_m-\bar Z(n))$; and CEM, a cross-entropy search over a linear score on the 19 features and a constant release offset, with as many training episodes as RL. Every baseline's release offset (and $\lambda$ for MPC-1+) is tuned on the 12 tuning instances. For reference we also quote the linear REINFORCE policy of [v1] and its decision-time search with $K=100$ samples, evaluated on the same test instances.

\paragraph{Protocol.}\label{sec:protocol} 40 test instances per setting; settings with noise use 5 noise realizations per instance, common to all methods. RL: 5 seeds, 300 iterations of $8\times8$ episodes ($3\times3$) or $6\times6$ episodes (other sizes), i.e.\ 19\,200 or 10\,800 training episodes per seed; the hyperparameters are given in Appendix~\ref{app:hyper}. Reported RL costs are averages over seeds of the per-instance costs. For paired comparisons we give the relative reduction of the mean cost, the 95\% percentile bootstrap interval of the mean paired difference (10\,000 resamples; a reduction is called significant when it excludes zero), the share of instances won, and the median and geometric mean of the per-instance cost ratio. Costs are heavy-tailed, so the geometric mean and the median describe the typical instance better than the mean.

\paragraph{Development runs.} The feature set, the network sizes, the step sizes and the choice of PPO with averaging were selected in development runs of 250 iterations with 3 or 5 seeds on the $6\times4$ exact and $10\times5$ noisy settings, evaluated on the same 40 test instances as here (Section~\ref{sec:dev}). The selection was among a handful of variants and the differences that drove it are large, but this reuse of the test instances may make the results of these two settings slightly optimistic. The other four settings, the transfer test sets (drawn with different random seeds) and the shop sizes $15\times8$ to $50\times20$ were not used during development.

%==============================================================================
\section{Results}\label{sec:results}
%==============================================================================

\subsection{The greedy deep policy against MPC-1+}

\begin{figure}[ht]
\centering
\includegraphics[width=\textwidth]{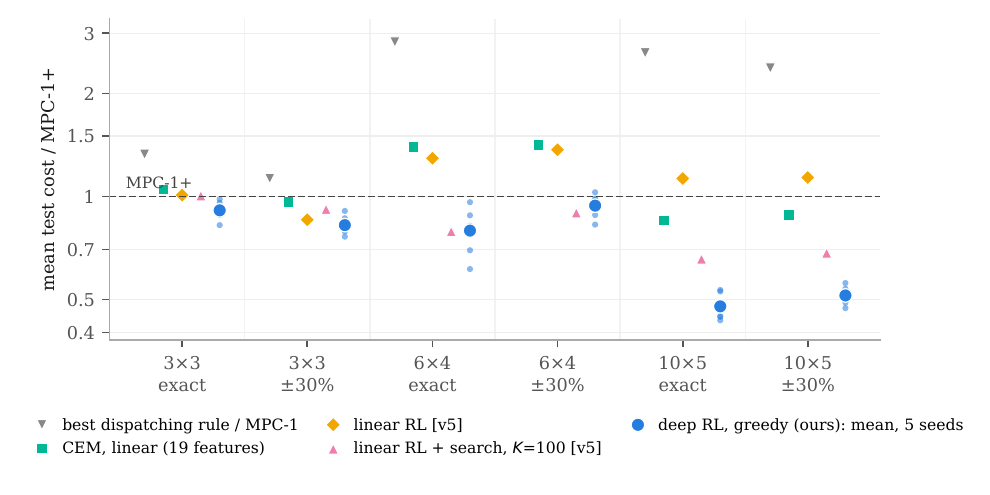}
\caption{Mean test cost relative to MPC-1+ (logarithmic scale; below the dashed line is better than MPC-1+). Small blue dots: the 5 training seeds of the deep policy, each evaluated greedily on the whole test set; large blue dot: their mean. The [v1] markers are the linear REINFORCE policy and its decision-time search with $K=100$ samples per round.}
\label{fig:main}
\end{figure}

Tables~\ref{tab:exact} and~\ref{tab:noisy} give the mean test cost of all methods, Table~\ref{tab:vsmpc} the paired comparison with MPC-1+, and Figure~\ref{fig:main} the costs relative to MPC-1+.

\begin{table}[ht]
\centering
\caption{Mean cost per episode ($\pm$ 95\% CI over the 40 test instances), exact durations; lower is better; bold: lowest. RL and CEM are averages over 5 seeds. $^{a}$~Exhaustive for $3\times3$, best of 3\,000 random sequences otherwise. $^{b}$~Rule schedules and 300 random-priority Giffler--Thompson schedules, terminal cost. $^{c}$~Cross-entropy search over a linear score on the 19 features and a constant offset. $^{d}$~Means over 5 seeds reported in [v1] on the same test instances; RL + search samples 100 schedules per round from the policy and picks the best with the max-plus model.}
\label{tab:exact}
\scriptsize
\setlength{\tabcolsep}{4pt}
\begin{tabular}{l rrr}
\toprule
Method & $3\times3$ & $6\times4$ & $10\times5$\\
\midrule
Random order & 34\,321 $\pm$ 11\,855 & 197\,753 $\pm$ 52\,924 & 419\,401 $\pm$ 90\,155 \\
EST / FIFO & 12\,910 $\pm$ 8\,632 & 68\,874 $\pm$ 33\,751 & 197\,822 $\pm$ 54\,862 \\
EDD & 45\,616 $\pm$ 18\,265 & 310\,314 $\pm$ 88\,266 & 782\,608 $\pm$ 146\,610 \\
Least slack & 42\,644 $\pm$ 21\,002 & 206\,357 $\pm$ 50\,691 & 514\,502 $\pm$ 111\,598 \\
SPT & 68\,049 $\pm$ 31\,927 & 467\,527 $\pm$ 150\,513 & 1\,483\,451 $\pm$ 364\,908 \\
Most work remaining (MWKR) & 16\,720 $\pm$ 10\,590 & 40\,303 $\pm$ 10\,444 & 159\,671 $\pm$ 44\,506 \\
MWKR, after operation & 20\,143 $\pm$ 11\,616 & 48\,755 $\pm$ 18\,183 & 122\,120 $\pm$ 52\,364 \\
MPC-1$^{a}$ & 18\,039 $\pm$ 8\,424 & 40\,976 $\pm$ 16\,728 & 210\,225 $\pm$ 45\,844 \\
MPC-1+$^{b}$ & 9\,728 $\pm$ 6\,569 & 14\,250 $\pm$ 7\,934 & 46\,444 $\pm$ 14\,404 \\
CEM, linear policy, 19 features$^{c}$ & 10\,179 $\pm$ 6\,088 & 19\,890 $\pm$ 7\,505 & 39\,439 $\pm$ 6\,306 \\
\midrule
Linear RL [v1]$^{d}$ & 9\,807 & 18\,428 & 52\,433 \\
Linear RL + search, $K=100$ [v1]$^{d}$ & 9\,777 & \textbf{11\,251} & 30\,489 \\
\midrule
\textbf{Deep RL, greedy (ours)} & \textbf{8\,858} $\pm$ 5\,745 & 11\,322 $\pm$ 4\,768 & \textbf{22\,158} $\pm$ 2\,402 \\
\bottomrule
\end{tabular}
\end{table}

\begin{table}[ht]
\centering
\caption{Mean cost per episode, durations with $\pm30\%$ noise (5 realizations per instance); same layout and notes as Table~\ref{tab:exact}.}
\label{tab:noisy}
\scriptsize
\setlength{\tabcolsep}{4pt}
\begin{tabular}{l rrr}
\toprule
Method & $3\times3$ & $6\times4$ & $10\times5$\\
\midrule
Random order & 37\,324 $\pm$ 11\,677 & 230\,688 $\pm$ 49\,006 & 652\,430 $\pm$ 113\,504 \\
EST / FIFO & 13\,827 $\pm$ 8\,500 & 72\,102 $\pm$ 29\,007 & 264\,044 $\pm$ 78\,852 \\
EDD & 52\,689 $\pm$ 18\,910 & 392\,341 $\pm$ 98\,404 & 1\,071\,872 $\pm$ 166\,556 \\
Least slack & 46\,290 $\pm$ 20\,222 & 242\,041 $\pm$ 62\,363 & 749\,984 $\pm$ 125\,300 \\
SPT & 73\,368 $\pm$ 31\,429 & 520\,913 $\pm$ 158\,283 & 1\,771\,868 $\pm$ 408\,315 \\
Most work remaining (MWKR) & 22\,080 $\pm$ 13\,053 & 60\,505 $\pm$ 15\,395 & 202\,012 $\pm$ 55\,234 \\
MWKR, after operation & 22\,078 $\pm$ 12\,479 & 62\,487 $\pm$ 21\,766 & 142\,485 $\pm$ 57\,994 \\
MPC-1$^{a}$ & 21\,933 $\pm$ 9\,580 & 62\,684 $\pm$ 20\,256 & 269\,912 $\pm$ 46\,458 \\
MPC-1+$^{b}$ & 12\,264 $\pm$ 8\,188 & 17\,015 $\pm$ 5\,798 & 60\,058 $\pm$ 8\,595 \\
CEM, linear policy, 19 features$^{c}$ & 11\,826 $\pm$ 6\,827 & 24\,034 $\pm$ 8\,747 & 52\,980 $\pm$ 9\,933 \\
\midrule
Linear RL [v1]$^{d}$ & 10\,486 & 23\,304 & 68\,226 \\
Linear RL + search, $K=100$ [v1]$^{d}$ & 11\,246 & \textbf{15\,245} & 41\,053 \\
\midrule
\textbf{Deep RL, greedy (ours)} & \textbf{10\,109} $\pm$ 6\,436 & 15\,996 $\pm$ 5\,831 & \textbf{30\,834} $\pm$ 3\,168 \\
\bottomrule
\end{tabular}
\end{table}

\begin{table}[ht]
\centering
\caption{Greedy deep RL policy (no decision-time search) versus MPC-1+, the best baseline in every setting. Reduction of the mean cost (positive favours RL; $^{*}$: the bootstrap 95\% interval of the mean paired difference, MPC-1+ minus RL, excludes zero); share of the 40 instances won; median and geometric mean of the per-instance cost ratio RL / MPC-1+ (below 1 favours RL); range over the 5 seeds of the share of instances won by a single policy.}
\label{tab:vsmpc}
\scriptsize
\setlength{\tabcolsep}{3.5pt}
\begin{tabular}{l rr r r r rr r}
\toprule
Setting & MPC-1+ & RL & Reduction & Bootstrap 95\% CI & Win & Median & Geo.\ mean & Win per seed\\
\midrule
$3\times3$, exact & 9\,728 & 8\,858 & +8.9\% & [$-$410,\ 2\,362] & 62.5\% & 0.73 & 0.82 & 65--72\% \\
$6\times4$, exact & 14\,250 & 11\,322 & +20.5\% & [$-$176,\ 6\,965] & 52.5\% & 0.99 & 0.98 & 45--60\% \\
$10\times5$, exact & 46\,444 & 22\,158 & +52.3\%$^{*}$ & [12\,321,\ 38\,410] & 75.0\% & 0.84 & 0.64 & 60--85\% \\
$3\times3$, $\pm30\%$ & 12\,264 & 10\,109 & +17.6\%$^{*}$ & [245,\ 4\,784] & 50.0\% & 0.99 & 0.91 & 48--60\% \\
$6\times4$, $\pm30\%$ & 17\,015 & 15\,996 & +6.0\% & [$-$665,\ 2\,606] & 67.5\% & 0.86 & 0.92 & 60--72\% \\
$10\times5$, $\pm30\%$ & 60\,058 & 30\,834 & +48.7\%$^{*}$ & [21\,674,\ 37\,687] & 95.0\% & 0.56 & 0.53 & 92--98\% \\
\bottomrule
\end{tabular}
\end{table}

\paragraph{Observations.}
\begin{itemize}[leftmargin=*]
\item \emph{Lower mean cost than MPC-1+ in all six settings, without search.} The reduction is 8.9\% and 17.6\% on the $3\times3$ shops (exact and noisy), 20.5\% and 6.0\% on the $6\times4$ shops, and 52.3\% and 48.7\% on the $10\times5$ shops; the bootstrap interval excludes zero for $3\times3$ with noise and for both $10\times5$ settings. In 29 of the 30 seed-setting pairs a single trained policy has a lower mean cost than MPC-1+; the exception is one seed on $6\times4$ with noise (17\,495 against 17\,015).
\item \emph{The gain is broad on the largest shops and concentrated on hard instances on the small ones.} On $10\times5$ with noise the policy is better on 95\% of the instances and its median cost ratio is 0.56; with exact durations it wins 75\% with median 0.84. On $3\times3$ with noise and on $6\times4$ with exact durations the median ratio is 0.99 and the policy wins on half of the instances: there the lower mean comes from instances on which MPC-1+ performs badly, while the two controllers are close on typical instances.
\item \emph{From [v1] to now.} Relative to the linear policy of [v1], the mean cost is lower by 3.6--57.7\% (largest on the $10\times5$ shops). The greedy deep policy is also below the search-augmented controller of [v1] ($K=100$) in four settings, by 9.4\% and 10.1\% ($3\times3$) and 27.3\% and 24.9\% ($10\times5$), and above it on the $6\times4$ shops by 0.6\% (exact) and 4.9\% (noisy). These comparisons are between means (not per-instance).
\item \emph{CEM in a linear class with the same features} is 13.0--43.8\% worse than the deep policy (Appendix~\ref{app:extra}), and better than MPC-1+ only on the $10\times5$ shops and on $3\times3$ with noise; the 19 features alone, with a linear score and a constant offset, do not explain the result.
\item \emph{Tardiness} (Appendix~\ref{app:extra}) follows the cost, except that MPC-1+ has a lower total tardiness on $3\times3$ with exact durations and on $6\times4$ with noise.
\end{itemize}

\subsection{Decision and training time}

\begin{table}[ht]
\centering
\caption{Online time per round in milliseconds (decision plus simulation, test episodes, compiled implementation, single process), training time per seed (300 iterations) and share of the max-plus simulator in the time spent inside training episodes. All numbers come from the runs of Tables~\ref{tab:exact}--\ref{tab:noisy}, on one machine.}
\label{tab:compute}
\scriptsize
\setlength{\tabcolsep}{4pt}
\begin{tabular}{l rrrr r r r}
\toprule
Setting & EST/FIFO & MPC-1 & MPC-1+ & Deep RL & MPC-1+ / RL & Training [s/seed] & Simulator share\\
\midrule
$3\times3$, exact & 0.046 & 0.11 & 16.5 & \textbf{0.22} & 76$\times$ & 56 & 10.8\% \\
$6\times4$, exact & 0.047 & 1.36 & 16.4 & \textbf{0.32} & 52$\times$ & 70 & 7.4\% \\
$10\times5$, exact & 0.056 & 2.79 & 19.1 & \textbf{0.52} & 37$\times$ & 155 & 4.4\% \\
$3\times3$, $\pm30\%$ & 0.044 & 0.10 & 15.4 & \textbf{0.17} & 91$\times$ & 56 & 10.8\% \\
$6\times4$, $\pm30\%$ & 0.048 & 1.37 & 16.4 & \textbf{0.26} & 63$\times$ & 72 & 7.3\% \\
$10\times5$, $\pm30\%$ & 0.056 & 2.81 & 19.2 & \textbf{0.45} & 43$\times$ & 161 & 4.3\% \\
\bottomrule
\end{tabular}
\end{table}

Table~\ref{tab:compute} shows that the deep policy decides in 0.17--0.52\,ms per round, 37 to 91 times faster than MPC-1+ (15--19\,ms), although it beats it on average; a dispatching rule takes about 0.05\,ms, so the neural score costs a factor 4--9 over a rule. Training takes about one minute per seed for the $3\times3$ and $6\times4$ shops and under three minutes for $10\times5$. Inside the training episodes the max-plus simulator takes only 4--11\% of the time, less than with the linear policy of [v1] (15--27\%): the decoding with the network now dominates. The value of the max-plus model in this application is therefore less its raw speed during training than its exactness, its cheap evaluation inside the features, and its use by the model-based baselines and by decision-time search.

\subsection{What the release head learned}\label{sec:release_res}

\begin{table}[ht]
\centering
\caption{State-dependent release dates versus the best constant offset. ``Constant'' is the deep routing policy of each seed with its release head replaced by the constant offset of the grid $\{0,0.1,\dots,2\}\,T$ that is best on the tuning instances (offsets selected over the seeds shown). Learned offsets: mean (and standard deviation within a policy) of $\tau_j(n)/T$ over the test job-rounds, averaged over seeds. Reduction: of the mean cost, positive favours the state-dependent release; $^{*}$: bootstrap interval excludes zero; geometric mean of the per-instance ratio state-dependent / constant.}
\label{tab:const}
\scriptsize
\setlength{\tabcolsep}{3.5pt}
\begin{tabular}{l r c r c r r r r}
\toprule
Setting & Constant & Offsets [$T$] & State-dep. & Learned $\tau/T$ & Reduction & Bootstrap 95\% CI & Win & Geo.\ mean\\
\midrule
$3\times3$, exact & 9\,039 & 0.75 & 8\,858 & 0.52 (0.19) & +2.0\% & [$-$52,\ 435] & 72.5\% & 0.95 \\
$6\times4$, exact & 12\,354 & 0.5, 0.75, 1 & 11\,322 & 0.56 (0.15) & +8.4\%$^{*}$ & [294,\ 1\,995] & 67.5\% & 0.93 \\
$10\times5$, exact & 25\,092 & 0.5 & 22\,158 & 0.47 (0.12) & +11.7\%$^{*}$ & [1\,704,\ 4\,219] & 80.0\% & 0.89 \\
$3\times3$, $\pm30\%$ & 10\,328 & 0.75, 1 & 10\,109 & 0.65 (0.19) & +2.1\%$^{*}$ & [84,\ 357] & 70.0\% & 0.92 \\
$6\times4$, $\pm30\%$ & 15\,293 & 0.75 & 15\,996 & 0.52 (0.17) & $-$4.6\% & [$-$3\,053,\ 713] & 60.0\% & 0.98 \\
$10\times5$, $\pm30\%$ & 36\,172 & 0.5, 0.75 & 30\,834 & 0.49 (0.14) & +14.8\%$^{*}$ & [3\,555,\ 7\,102] & 85.0\% & 0.84 \\
\bottomrule
\end{tabular}
\end{table}

\begin{figure}[ht]
\centering
\includegraphics[width=\textwidth]{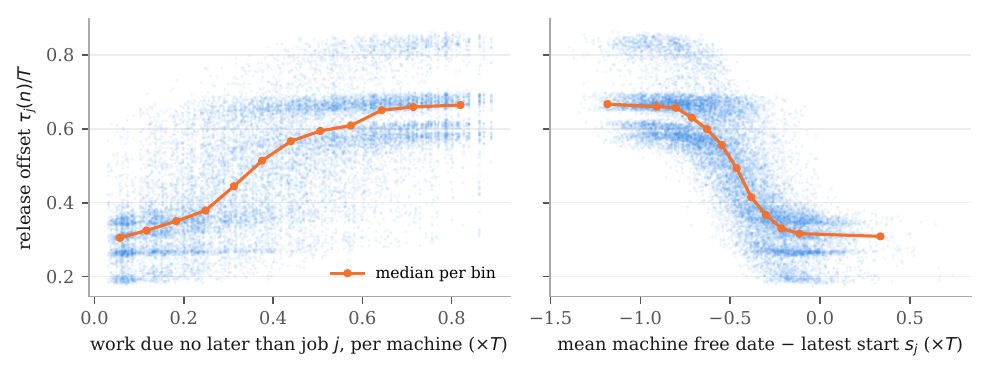}
\caption{Release offsets chosen by the five $10\times5$ policies of the transfer experiment on 40 instances with $\pm30\%$ noise (one dot per job and round; orange: median per bin). Left: the lead time grows with the work due before the job. Right: it shrinks when the machines are already busy past the job's latest start. The horizontal bands are the different seeds.}
\label{fig:release}
\end{figure}

Replacing the learned release policy by the best constant offset (Table~\ref{tab:const}) raises the mean cost by 8.4\% ($6\times4$, exact), 11.7\% and 14.8\% ($10\times5$), significantly, and by about 2\% on the $3\times3$ shops (significant only with noise); on $6\times4$ with noise the constant offset is 4.6\% better in mean, not significantly, while the geometric-mean ratio (0.98) still slightly favours the learned release. The learned lead times are much shorter than in [v1] (about $0.5\,T$ against $0.94$--$1.30\,T$) and vary from job to job (within-policy standard deviation $0.12$--$0.19\,T$). In the $10\times5$ policies of Figure~\ref{fig:release} the release date is later than the end of the job's previous batch, hence actually decides when the batch starts, in 71\% of the job-rounds; in [v1] the corresponding share was 14--18\% at an offset of $1.0\,T$ (EST/FIFO, exact durations). The learned rule is interpretable: across the five seeds the offset has a Spearman correlation of $+0.72$ to $+0.85$ with the work due before the job (more work ahead, more lead time) and of $-0.81$ to $-0.95$ with the mean machine free date relative to the job's latest start (when the shop is already backlogged, releasing earlier only creates queues). These features are correlated with each other through the common reference $s_j$, so the correlations describe the policy, not separate causal effects.

Giving the learned release policy to the baselines (Appendix~\ref{app:abl}) does not help them: it changes the cost of MPC-1+ by $-5.8\%$ to $+47.1\%$ and makes most rules worse on the $10\times5$ shops. The release head is co-adapted to the learned routing. MPC-1+ remains the best baseline under this release policy, and the deep policy beats it by 3.3--67.6\% (significantly in four settings), so the advantage of the deep policy is not an artefact of the release dates either.

\subsection{Which ingredients matter: development runs}\label{sec:dev}

\begin{table}[ht]
\centering
\caption{Development runs (250 iterations, same test instances; 3 seeds on $6\times4$ exact, 5 seeds on $10\times5$ noisy). Mean test cost and geometric mean of the per-instance cost ratio to the reference row of each block. All runs use the state-dependent release head and checkpoint selection on the tuning instances.}
\label{tab:dev}
\scriptsize
\setlength{\tabcolsep}{4pt}
\begin{tabular}{l l r r}
\toprule
Setting & Variant & Mean cost & Geo.\ ratio\\
\midrule
$6\times4$, exact & REINFORCE, MLP, 19 features (reference) & 13\,334 & 1.00\\
 & REINFORCE, MLP, 7 features & 24\,555 & --\\
 & REINFORCE, linear score, 19 features & 15\,691 & --\\
 & REINFORCE, MLP, 19 features, step $0.005$ & 15\,091 & --\\
\addlinespace
$6\times4$, exact & PPO + Polyak averaging (reference) & 12\,444 & 1.00\\
 & PPO without averaging & 14\,455 & 1.04\\
 & PPO + averaging, per-instance advantage scaling & 13\,336 & 1.05\\
 & PPO + averaging, step $0.02$ & 13\,940 & 1.10\\
 & REINFORCE & 13\,334 & 1.10\\
\addlinespace
$10\times5$, $\pm30\%$ & PPO + Polyak averaging (reference) & 30\,499 & 1.00\\
 & REINFORCE & 47\,210 & 1.52\\
\bottomrule
\end{tabular}
\end{table}

\begin{figure}[ht]
\centering
\includegraphics[width=\textwidth]{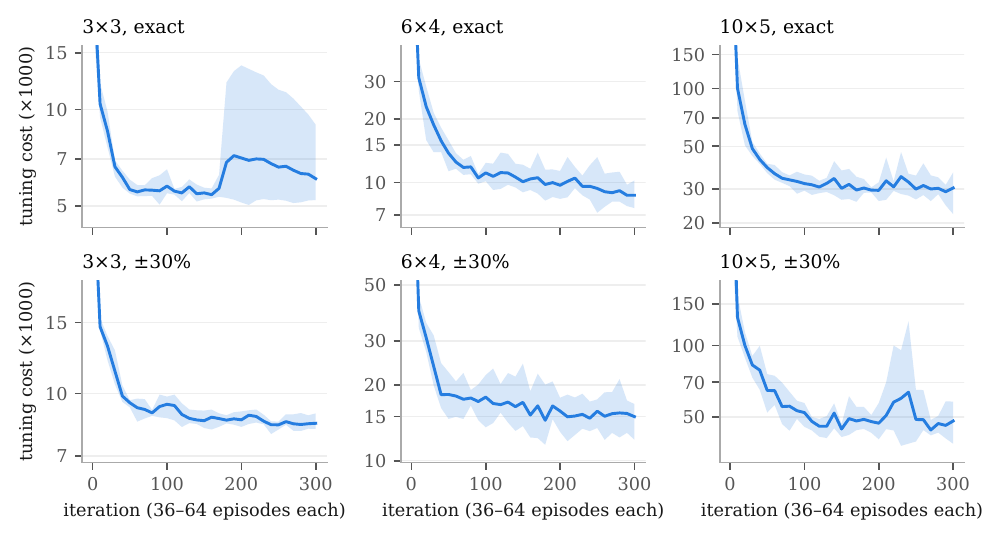}
\caption{Training curves of the final runs: cost of the averaged greedy policy on the 12 tuning instances, evaluated every 10 iterations (line: mean of the 5 seeds; band: minimum--maximum over seeds; logarithmic scale). The deployed checkpoint is the best point of each seed. On $3\times3$ with exact durations one seed deteriorates after iteration 160; checkpoint selection keeps its earlier policy.}
\label{fig:curves}
\end{figure}

Table~\ref{tab:dev} summarizes the development runs that led to the final design (the geometric ratio is missing where per-instance costs were not stored). The richer features matter most: with the same network and algorithm, going from 7 to 19 features lowers the mean cost from 24\,555 to 13\,334 on $6\times4$; with the 19 features, the MLP is 15\% better than a linear score. The training algorithm matters most on the larger shop: at the same episode budget, PPO with averaging reaches 30\,499 on $10\times5$ with noise against 47\,210 for REINFORCE, a per-instance cost ratio of $1/1.52=0.66$, better on all 40 instances and for every seed. On $6\times4$ the gain of PPO is smaller (about 9\% per instance), and averaging mainly removes a bad seed. Figure~\ref{fig:curves} shows the training curves of the final runs.

\subsection{Zero-shot transfer across shop sizes}\label{sec:transfer}

\begin{figure}[ht]
\centering
\includegraphics[width=\textwidth]{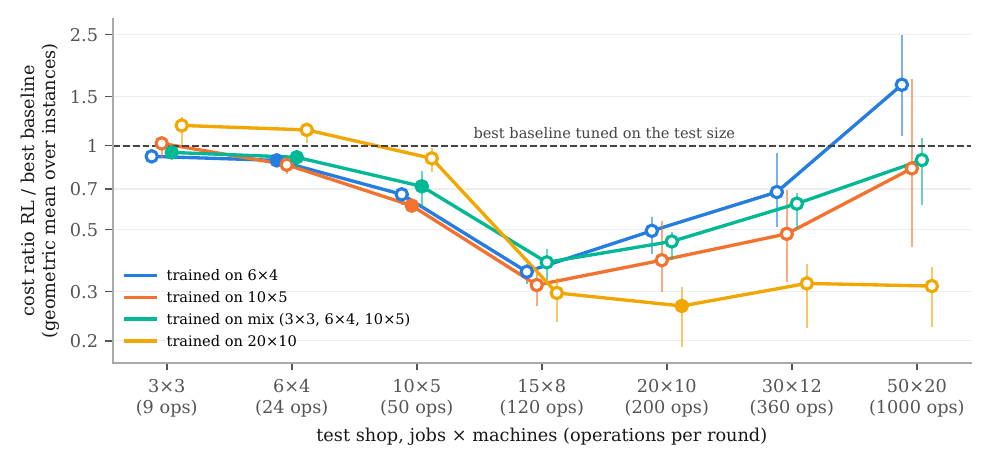}
\caption{Zero-shot transfer across shop sizes. Geometric-mean cost ratio of RL to the best baseline tuned on the test size (logarithmic scale; below the dashed line RL is better). Filled markers: the test size was a training size; hollow: unseen size. Vertical bars: range over the 5 seeds.}
\label{fig:transfer}
\end{figure}

\paragraph{Setup.} We trained policies (PPO with averaging, 300 iterations of $6\times6$ episodes, $\pm30\%$ noise, 5 seeds) on four specifications: $6\times4$ shops, $10\times5$ shops, a mixture in which every training instance is drawn as $3\times3$, $6\times4$ or $10\times5$, and $20\times10$ shops. Checkpoints were selected on tuning instances of the training sizes only. Every policy was then evaluated, without any retraining or tuning, on 40 test instances (5 noise realizations each) of seven sizes from $3\times3$ to $50\times20$, drawn with seeds different from those of the previous sections. The baselines (the six rules and MPC-1+) were tuned on each test size, which favours them. Table~\ref{tab:transfer} and Figure~\ref{fig:transfer} report the geometric mean of the per-instance cost ratio of RL to the best tuned baseline of each size.

\begin{table}[ht]
\centering
\caption{Zero-shot transfer: geometric mean over the 40 test instances of the cost ratio RL / best baseline tuned on the test size (below 1 favours RL), with the share of instances won in parentheses. Policies: mean over 5 seeds of the per-instance costs. $^{\dagger}$: the test size was a training size. Bold: best training specification for the test size. $^{e}$~Mixture of $3\times3$, $6\times4$ and $10\times5$. MWKR-a: MWKR counting the work after the operation. Costs and per-seed ranges in Appendix~\ref{app:transfer}.}
\label{tab:transfer}
\scriptsize
\setlength{\tabcolsep}{3pt}
\begin{tabular}{l ccccccc}
\toprule
Trained on & $3\times3$ & $6\times4$ & $10\times5$ & $15\times8$ & $20\times10$ & $30\times12$ & $50\times20$\\
\midrule
$6\times4$ & \textbf{0.92} (70\%) & 0.89$^{\dagger}$ (45\%) & 0.67 (100\%) & 0.35 (100\%) & 0.50 (95\%) & 0.68 (90\%) & 1.65 (0\%) \\
$10\times5$ & 1.02 (60\%) & \textbf{0.85} (55\%) & \textbf{0.61$^{\dagger}$} (98\%) & 0.32 (100\%) & 0.39 (100\%) & 0.48 (100\%) & 0.83 (82\%) \\
mix$^{e}$ & 0.95$^{\dagger}$ (65\%) & 0.91$^{\dagger}$ (42\%) & 0.71$^{\dagger}$ (98\%) & 0.38 (100\%) & 0.45 (100\%) & 0.62 (95\%) & 0.89 (68\%) \\
$20\times10$ & 1.18 (42\%) & 1.14 (30\%) & 0.90 (35\%) & \textbf{0.30} (100\%) & \textbf{0.27$^{\dagger}$} (100\%) & \textbf{0.32} (100\%) & \textbf{0.31} (100\%) \\
\midrule
Best tuned baseline & MPC-1+ & MPC-1+ & MPC-1+ & MWKR-a & MWKR-a & MWKR-a & MWKR-a \\
\bottomrule
\end{tabular}
\end{table}

\paragraph{Observations.}
\begin{itemize}[leftmargin=*]
\item \emph{Transfer to larger shops works.} A policy trained on $6\times4$ shops (24 operations per round) is better than every tuned baseline on all 40 instances of the $10\times5$ and $15\times8$ shops and on 95\% of the $20\times10$ instances; on $10\times5$ its ratio (0.67) is close to that of the policy trained on $10\times5$ itself (0.61). The policy trained on $20\times10$ shops keeps a ratio of 0.30--0.32 on $15\times8$, $30\times12$ and $50\times20$ shops and wins on all instances of the four larger sizes; on $50\times20$ shops (1\,000 operations per round, five times the training size) its mean cost is 16.6 million against 52.6 million for the best rule.
\item \emph{Transfer has a range.} Training on small shops stops paying off when the test shop is much larger: the $6\times4$ policies are worse than the best rule on $50\times20$ shops (ratio 1.65, no instance won), and the $10\times5$ and mixed policies degrade from about 0.4 at $20\times10$ to 0.83--0.89 at $50\times20$, with large seed-to-seed spread (one $10\times5$ seed has ratio 1.73). Transfer to \emph{smaller} shops fails for the $20\times10$ policies, which are worse than MPC-1+ on $3\times3$ and $6\times4$ shops (1.18 and 1.14).
\item \emph{The mixture does not help.} Training on a mixture of the three small sizes is never better than training on the single size $6\times4$ or $10\times5$, even on its own training sizes. With batch-normalized advantages the larger, costlier instances dominate the gradient; we did not investigate other weightings.
\item \emph{Scale of the costs on the large shops.} From $15\times8$ on, the costs reach millions, mainly because the cost~\eqref{eq:cost} is quadratic in date deviations whose natural scale, the period $T$, grows with the shop (median $T$ of 21 for $3\times3$, 130 for $20\times10$ and 315 for $50\times20$), and because there are more jobs. In units of the period, the weighted root-mean-square deviation per job and round, $\sqrt{C/(NJ)}/T$ with $C=\sum_nc_n$ the cost of an episode (median over the test instances), is 0.42--0.61 for the $20\times10$ policies on the four larger sizes, against 0.29--0.49 for all policies on the three smaller ones; that of the best tuned baseline is 0.82--1.08 on the larger sizes against 0.35--0.47 on the smaller ones. At these sizes the best baseline is the MWKR rule: MPC-1+, with 300 random candidates in an exponentially larger space and a one-round horizon, falls behind it.
\end{itemize}

%==============================================================================
\section{Discussion and Limitations}\label{sec:disc}
%==============================================================================

\paragraph{Why the deep policy no longer needs search.} Our interpretation, which the experiments support but do not prove, is that MPC-1+ and the search of [v1] both obtained their advantage from a one-step look-ahead computed with the max-plus model, and that the deep policy now receives such a look-ahead as input (features 8--14 are max-plus computations on the partial schedule) and learns, over thousands of episodes, how to weigh it against the state of the shop and the horizon. A one-round MPC evaluates a few hundred complete schedules; the policy evaluates one decision at a time, but with knowledge distilled from many rounds and with a release policy that shapes the next round. The comparison is clearest on the $10\times5$ shops, where the number of active schedules is largest and 300 random candidates cover least of it.

\paragraph{What is supported.} (i) Without decision-time search, a neural policy trained on the exact max-plus model has a lower mean cost than a non-myopic one-round MPC in six settings out of six, significantly in three, and decides 37--91 times faster. (ii) The state-dependent release dates are used (they bind in most job-rounds) and improve the cost by 8--15\% on the $6\times4$ exact and $10\times5$ shops; the learned rule is interpretable. (iii) One network transfers zero-shot to larger shops, up to five times its training size for the $20\times10$ policy, against baselines tuned on the target size.

\paragraph{What is not shown.} All instances come from one random family with $\rho=1.1$, uniform durations and random routes; we did not test standard job-shop benchmarks or other systems. The baselines are one-round MPC controllers; a longer-horizon MPC, a mixed-integer formulation or a policy with decision-time search on top of the deep policy could change the ranking, and we did not run the search of [v1] with the deep policy. On the small shops the advantage over MPC-1+ is not significant in three settings, and in two of them the median instance is a tie. The design choices were selected on two of the six settings using the test instances (Section~\ref{sec:protocol}). At sizes $15\times8$ and above the best baseline is a dispatching rule, since MPC-1+ falls behind it, so the large advantage of the policies there is measured against a weaker reference than on the small shops. Timings come from one machine and one process; the training curves of some seeds are not monotone, and checkpoint selection on 12 instances is itself noisy. Finally, the speed of the max-plus simulator, the main argument of [v1], is not the bottleneck of deep RL training here (4--11\% of the episode time); the benefit of the max-plus formulation in this paper lies in its exactness, in the cheap max-plus features and in the structural properties that make the policy live and size-independent.

%==============================================================================
\section{Conclusion}
%==============================================================================

Learning in the tropics scales. Moving from a linear dispatching score to a small neural network, from 7 to 19 features computed on the partial max-plus schedule, from a constant to a state-dependent release offset, and from REINFORCE to a PPO update written for the factorized hybrid action of switched max-plus systems, turns a policy that needed decision-time search to compete with a non-myopic one-round MPC into one that beats it on average by itself in every setting we tested, at a small fraction of its decision time, and that can be trained on small shops and run on shops several times larger.

\section*{Acknowledgments and use of AI tools}
The extensions of the code (neural policy, features, PPO, transfer experiments, verification checks) and a first draft of this paper were developed with Claude Opus 5.5 (Anthropic) in November 2026. The experiments reported in the tables were run by the author. The code is available under MIT license at \href{https://github.com/boussad83/maxplus-rl}{github.com/boussad83/maxplus-rl}.

%==============================================================================
\clearpage
\appendix
\section{Hyperparameters}\label{app:hyper}
\begin{table}[ht]
\centering
\caption{Hyperparameters of the deep policy (all settings and the transfer experiment).}
\scriptsize
\begin{tabular}{l l}
\toprule
Routing head & MLP $19\to32\to32\to1$, $\tanh$, 1\,729 parameters; output-layer init.\ scale $0.1$\\
Release head & MLP $11\to16\to1$, $\tanh$, 209 parameters; offset $0.5\,T\,\mathrm{softplus}(\cdot)$\\
Exploration & softmax at temperature 1; Gaussian $\sigma$ from 0.5, $\times0.99$ per iteration, floor 0.1\\
Rollouts & 300 iterations; $8\times8$ episodes ($3\times3$) or $6\times6$; common noise per instance\\
Advantages & reward-to-go, undiscounted; baseline: mean over the rollouts of the instance and round\\
 & normalized over the batch\\
PPO & 4 epochs $\times$ 4 minibatches; clip 0.2; entropy 0.01; KL early stop at $1.5\times0.02$\\
Optimizer & Adam ($0.9$, $0.999$); step 0.01 (routing), 0.03 (release); linear decay to 10\%\\
Averaging and selection & Polyak factor 0.9; tuning evaluation every 10 iterations on 12 instances; best checkpoint\\
Baselines & offsets $\{0,0.1,0.25,0.5,\dots,2\}\,T$; MPC-1+: $\lambda\in\{0,0.3,1,3\}$, 300 candidates\\
 & CEM: population 24, 6 elite, same number of episodes as RL\\
\bottomrule
\end{tabular}
\end{table}

\section{Additional Results}\label{app:extra}
\begin{table}[h]
\centering
\caption{Mean total tardiness per episode (sum over rounds and jobs of the positive part of $y_j-Z_j$); bold: lowest. Notes as in Table~\ref{tab:exact}.}
\scriptsize
\setlength{\tabcolsep}{3pt}
\begin{tabular}{l rrr rrr}
\toprule
& \multicolumn{3}{c}{Exact durations} & \multicolumn{3}{c}{$\pm30\%$ noise}\\
\cmidrule(lr){2-4}\cmidrule(lr){5-7}
Method & $3\times3$ & $6\times4$ & $10\times5$ & $3\times3$ & $6\times4$ & $10\times5$\\
\midrule
Random order & 336.0 & 1\,288.2 & 2\,357.9 & 359.0 & 1\,387.8 & 3\,077.0 \\
EST / FIFO & 133.6 & 489.1 & 1\,293.0 & 139.1 & 561.9 & 1\,544.3 \\
EDD & 383.0 & 1\,648.3 & 3\,533.2 & 428.2 & 1\,894.4 & 4\,212.6 \\
Least slack & 362.8 & 1\,374.8 & 2\,840.1 & 392.3 & 1\,454.9 & 3\,533.1 \\
SPT & 426.7 & 1\,914.3 & 4\,627.8 & 459.7 & 2\,058.0 & 5\,151.4 \\
Most work remaining (MWKR) & 169.2 & 415.3 & 1\,070.9 & 201.8 & 574.8 & 1\,356.9 \\
MWKR, after operation & 176.7 & 453.8 & 992.1 & 199.5 & 573.0 & 1\,019.8 \\
MPC-1$^{a}$ & 238.0 & 546.2 & 1\,732.0 & 269.9 & 717.3 & 2\,014.9 \\
MPC-1+$^{b}$ & \textbf{93.3} & 183.8 & 533.1 & 138.5 & \textbf{195.9} & 404.0 \\
CEM, linear policy, 19 features$^{c}$ & 131.5 & 253.0 & 408.5 & 148.0 & 290.5 & 576.0 \\
\midrule
\textbf{Deep RL, greedy (ours)} & 112.1 & \textbf{153.8} & \textbf{268.4} & \textbf{121.8} & 214.7 & \textbf{377.1} \\
\bottomrule
\end{tabular}
\end{table}

\begin{table}[h]
\centering
\caption{Test cost of each training seed of the deep policy, mean, standard deviation over seeds relative to the mean, and number of seeds whose mean cost is below that of MPC-1+.}
\scriptsize
\setlength{\tabcolsep}{4pt}
\begin{tabular}{l rrrrr r r r}
\toprule
Setting & Seed 0 & Seed 1 & Seed 2 & Seed 3 & Seed 4 & Mean & Std./mean & Below MPC-1+\\
\midrule
$3\times3$, exact & 9\,322 & 8\,018 & 9\,551 & 8\,588 & 8\,813 & 8\,858 & 6.9\% & 5/5 \\
$6\times4$, exact & 13\,712 & 9\,918 & 8\,740 & 12\,547 & 11\,694 & 11\,322 & 17.7\% & 5/5 \\
$10\times5$, exact & 24\,739 & 20\,169 & 20\,746 & 20\,637 & 24\,502 & 22\,158 & 10.2\% & 5/5 \\
$3\times3$, $\pm30\%$ & 9\,684 & 9\,356 & 9\,796 & 10\,587 & 11\,123 & 10\,109 & 7.2\% & 5/5 \\
$6\times4$, $\pm30\%$ & 14\,077 & 15\,017 & 17\,495 & 16\,645 & 16\,746 & 15\,996 & 8.8\% & 4/5 \\
$10\times5$, $\pm30\%$ & 33\,521 & 29\,355 & 32\,244 & 28\,311 & 30\,739 & 30\,834 & 6.8\% & 5/5 \\
\bottomrule
\end{tabular}
\end{table}

\clearpage
\section{Baselines with the Learned Release Policy}\label{app:abl}
\begin{table}[h]
\centering
\caption{RL versus MPC-1+ when MPC-1+ uses the release policy learned by each RL seed (mean over seeds), instead of its own tuned offset. Reduction: of the mean cost, positive favours RL; $^{*}$: bootstrap interval excludes zero.}
\scriptsize
\setlength{\tabcolsep}{4pt}
\begin{tabular}{l r r r r r r}
\toprule
Setting & MPC-1+, own offset & MPC-1+, learned release & RL & Reduction & Bootstrap 95\% CI & Win\\
\midrule
$3\times3$, exact & 9\,728 & 9\,161 ($-$5.8\%) & 8\,858 & +3.3\% & [$-$938,\ 1\,797] & 55.0\% \\
$6\times4$, exact & 14\,250 & 14\,491 (+1.7\%) & 11\,322 & +21.9\%$^{*}$ & [219,\ 7\,466] & 45.0\% \\
$10\times5$, exact & 46\,444 & 68\,327 (+47.1\%) & 22\,158 & +67.6\%$^{*}$ & [26\,584,\ 67\,926] & 70.0\% \\
$3\times3$, $\pm30\%$ & 12\,264 & 12\,485 (+1.8\%) & 10\,109 & +19.0\%$^{*}$ & [462,\ 4\,996] & 35.0\% \\
$6\times4$, $\pm30\%$ & 17\,015 & 18\,191 (+6.9\%) & 15\,996 & +12.1\% & [$-$159,\ 5\,288] & 75.0\% \\
$10\times5$, $\pm30\%$ & 60\,058 & 63\,063 (+5.0\%) & 30\,834 & +51.1\%$^{*}$ & [21\,637,\ 44\,004] & 95.0\% \\
\bottomrule
\end{tabular}
\end{table}

\begin{table}[h]
\centering
\caption{Mean test cost of every baseline with the learned release policy (mean over the 5 seeds) and, in parentheses, the change relative to its own tuned offset.}
\scriptsize
\setlength{\tabcolsep}{2pt}
\resizebox{\textwidth}{!}{%
\begin{tabular}{l rrr rrr}
\toprule
& \multicolumn{3}{c}{Exact durations} & \multicolumn{3}{c}{$\pm30\%$ noise}\\
\cmidrule(lr){2-4}\cmidrule(lr){5-7}
Method & $3\times3$ & $6\times4$ & $10\times5$ & $3\times3$ & $6\times4$ & $10\times5$\\
\midrule
Random order & 37\,745 (+10.0\%) & 190\,659 ($-$3.6\%) & 495\,917 (+18.2\%) & 39\,788 (+6.6\%) & 240\,133 (+4.1\%) & 696\,776 (+6.8\%) \\
EST / FIFO & 12\,836 ($-$0.6\%) & 67\,276 ($-$2.3\%) & 205\,884 (+4.1\%) & 13\,588 ($-$1.7\%) & 72\,599 (+0.7\%) & 284\,316 (+7.7\%) \\
EDD & 44\,482 ($-$2.5\%) & 313\,737 (+1.1\%) & 845\,479 (+8.0\%) & 50\,148 ($-$4.8\%) & 397\,126 (+1.2\%) & 1\,119\,605 (+4.5\%) \\
Least slack & 44\,044 (+3.3\%) & 211\,178 (+2.3\%) & 617\,253 (+20.0\%) & 47\,075 (+1.7\%) & 260\,365 (+7.6\%) & 844\,721 (+12.6\%) \\
SPT & 66\,522 ($-$2.2\%) & 474\,173 (+1.4\%) & 1\,592\,884 (+7.4\%) & 73\,568 (+0.3\%) & 534\,629 (+2.6\%) & 1\,835\,335 (+3.6\%) \\
MWKR & 16\,671 ($-$0.3\%) & 45\,989 (+14.1\%) & 205\,355 (+28.6\%) & 21\,885 ($-$0.9\%) & 72\,971 (+20.6\%) & 251\,254 (+24.4\%) \\
MWKR, after operation & 20\,449 (+1.5\%) & 54\,368 (+11.5\%) & 162\,092 (+32.7\%) & 22\,426 (+1.6\%) & 72\,174 (+15.5\%) & 187\,821 (+31.8\%) \\
MPC-1 & 18\,373 (+1.9\%) & 39\,128 ($-$4.5\%) & 248\,881 (+18.4\%) & 21\,998 (+0.3\%) & 52\,758 ($-$15.8\%) & 314\,344 (+16.5\%) \\
MPC-1+ & 9\,161 ($-$5.8\%) & 14\,491 (+1.7\%) & 68\,327 (+47.1\%) & 12\,485 (+1.8\%) & 18\,191 (+6.9\%) & 63\,063 (+5.0\%) \\
\bottomrule
\end{tabular}}
\end{table}

\clearpage
\section{Transfer: Costs and Seed Ranges}\label{app:transfer}
\begin{table}[h]
\centering
\caption{Transfer experiment: mean test cost of the MWKR rule counting the work after the operation (MWKR-a), of MPC-1+ (both tuned on the test size) and of the policies of each training specification (mean over 5 seeds).}
\scriptsize
\setlength{\tabcolsep}{4pt}
\begin{tabular}{l rr rrrr}
\toprule
Test shop & MWKR-a & MPC-1+ & RL, $6\times4$ & RL, $10\times5$ & RL, mix & RL, $20\times10$\\
\midrule
$3\times3$ & 13\,219 & 5\,936 & 5\,576 & 6\,195 & 5\,680 & 6\,438 \\
$6\times4$ & 74\,939 & 20\,573 & 14\,078 & 14\,113 & 14\,641 & 17\,024 \\
$10\times5$ & 151\,142 & 76\,074 & 40\,694 & 37\,956 & 44\,576 & 51\,180 \\
$15\times8$ & 1\,035\,929 & 1\,083\,617 & 387\,955 & 341\,055 & 390\,370 & 263\,368 \\
$20\times10$ & 3\,020\,383 & 4\,450\,012 & 1\,574\,955 & 1\,182\,316 & 1\,282\,725 & 696\,819 \\
$30\times12$ & 7\,291\,683 & 19\,467\,626 & 5\,066\,232 & 3\,429\,498 & 4\,087\,756 & 1\,922\,656 \\
$50\times20$ & 52\,620\,817 & 172\,442\,933 & 87\,467\,129 & 44\,501\,944 & 46\,495\,690 & 16\,613\,764 \\
\bottomrule
\end{tabular}
\end{table}

\begin{table}[h]
\centering
\caption{Transfer experiment: range over the 5 seeds of the geometric-mean cost ratio to the best tuned baseline.}
\scriptsize
\setlength{\tabcolsep}{5pt}
\begin{tabular}{l cccc}
\toprule
Test shop & RL, $6\times4$ & RL, $10\times5$ & RL, mix & RL, $20\times10$\\
\midrule
$3\times3$ & 0.88--0.95 & 0.90--1.05 & 0.90--0.97 & 1.01--1.27 \\
$6\times4$ & 0.85--0.93 & 0.79--0.87 & 0.83--0.96 & 1.02--1.17 \\
$10\times5$ & 0.61--0.70 & 0.58--0.63 & 0.60--0.81 & 0.81--0.98 \\
$15\times8$ & 0.32--0.38 & 0.27--0.35 & 0.33--0.43 & 0.23--0.33 \\
$20\times10$ & 0.41--0.56 & 0.30--0.54 & 0.39--0.49 & 0.19--0.31 \\
$30\times12$ & 0.51--0.94 & 0.33--0.70 & 0.50--0.68 & 0.22--0.38 \\
$50\times20$ & 1.08--2.50 & 0.43--1.73 & 0.61--1.06 & 0.22--0.37 \\
\bottomrule
\end{tabular}
\end{table}

\end{document}